\documentclass[conference]{IEEEtran}
\IEEEoverridecommandlockouts

\usepackage{times}

\usepackage[numbers]{natbib}
\usepackage{multicol}
\usepackage[bookmarks=true]{hyperref}
\usepackage{graphicx}
\usepackage{booktabs}
\usepackage{amsmath}
\usepackage{cleveref}
\crefname{figure}{Fig.}{Figs.}
\Crefname{figure}{Fig.}{Figs.}

\crefname{table}{Table}{Tables}
\Crefname{table}{Table}{Tables}

\begin{document}

% paper title
\title{Agentic Real-to-Sim Mapping for Robot Localisation}

\author{\IEEEauthorblockN{%
Shaohong Zhong\textsuperscript{1,2,\textdagger},
Junghyun Kim\textsuperscript{1,3},
Ngseo Kim\textsuperscript{1,3},
Wenjin Fu\textsuperscript{1},
Boyuan Chen\textsuperscript{1},
Yifu Tao\textsuperscript{4} and
Jan Liphardt\textsuperscript{1,5}%
\thanks{%
\hspace*{-\parindent}%
\textsuperscript{1}\,OpenMind, San Francisco, United States\newline
\textsuperscript{2}\,University of Oxford, Oxford, United Kingdom\newline
\textsuperscript{3}\,Seoul National University, Seoul, South Korea\newline
\textsuperscript{4}\,The Hong Kong Polytechnic University, Hong Kong, China\newline
\textsuperscript{5}\,Stanford University, Stanford, United States%
}%
\thanks{%
\hspace*{-\parindent}%
\textsuperscript{\textdagger}\,This paper describes work Shaohong Zhong performed at OpenMind and is not associated with the University of Oxford.%
}
}}
\maketitle

\begin{abstract}

Mobile robots rely on accurate and descriptive maps of their environment to localise. However, storing and processing such maps can be costly, especially on robots with limited onboard computational resources. This calls for compact and interpretable maps that preserve localisation-relevant details. We present an agentic real-to-sim mapping pipeline that uses localisation feedback to guide agents with complementary roles in constructing a compact computer-aided design (CAD) map from a single mapping sequence. The pipeline assigns agents the roles of planner, drafter, or checker, and tasks the agents to model the site as a 3D scene composed of named building elements. It also provides map evaluation tools that focus on assessing the fidelity and geometric constraints of the agent-built map, to guide the agents to iteratively refine the geometry of the map. Across different tasks such as pose tracking, localisation with a narrow lidar, and global start-up, the agent-built maps reduce storage by a factor of 630-820 relative to the lidar maps used for localisation while achieving comparable accuracy and robustness. Compared to other compression baselines, the pipeline reduces storage by an additional factor of 10 without compromising performance. Results also demonstrate that agent-built maps provide accurate semantic labels that allow easy interpretability by operators.

\end{abstract}

\IEEEpeerreviewmaketitle

\section{Introduction}
\label{sec:introduction}

\begin{figure*}[ht]
    \centering
    \includegraphics[width=0.925\textwidth]{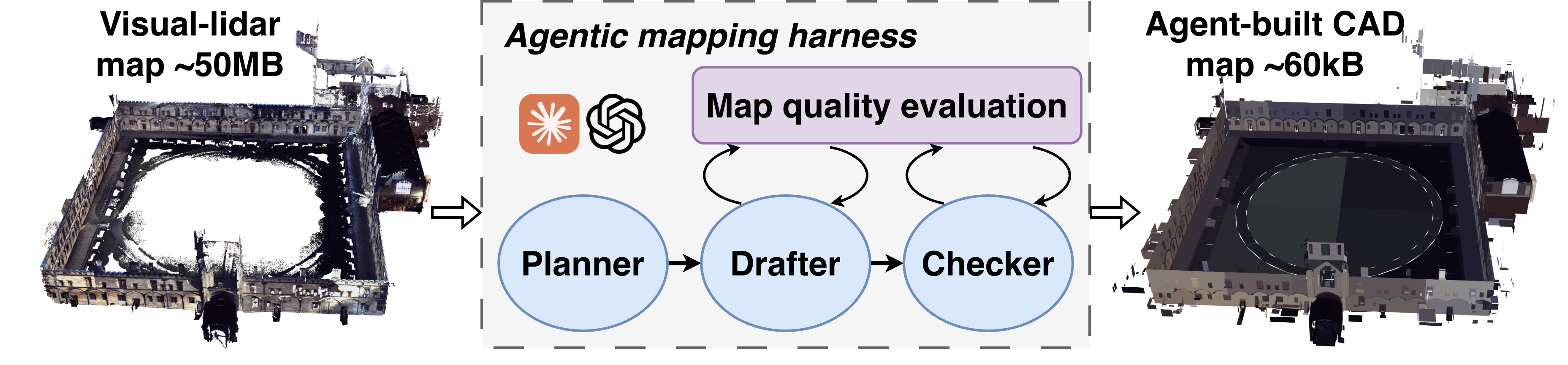}
    \caption{Overview of the agentic mapping pipeline. From the input mapping sequence, the planner identifies structures to retain, the drafter creates the CAD model, and the checker reviews the resulting map. A map quality evaluation is used to guide the agents for iterative map refinement.}
    \label{fig:overview}
\end{figure*}

Reliable and efficient localisation is key for enabling mobile robots to carry out tasks such as site inspection successfully~\citep{stuhrenberg2025liobim}. In these tasks, an accurate and informative map of the environment is important to facilitate robot localisation and operator inspection. Typically, these maps are built beforehand using range sensors such as lidar and stored as 3D maps. However, such dense maps can be costly to store and process~\citep{yin20213d,liu2023error}. Given the computational constraints on board, this creates a trade-off between the compactness of the map and the amount of detail it can capture for accurate localisation.

To localise against such a lidar map, a robot typically estimates its pose by aligning scans from the onboard lidar sensor with surfaces in the map~\citep{blanco-claraco2025flexible}. Thus, map compression should preserve the shape, position, and orientation of surfaces that constrain this alignment, while simplifying geometry that has limited contribution to alignment~\citep{liu2023error}. It should also distinguish between permanent and temporary structures~\citep{stuhrenberg2025liobim}. Prior methods have constructed explicit maps from lidar measurements, retaining points according to observation frequency~\citep{yin20213d} or applying filters tailored to the localisation task~\citep{blanco-claraco2025flexible}. Learning-based methods have attempted to encode surface geometry in a compact neural representation fitted to the scans~\citep{zhong2023shinemapping}. Another family uses the structure of the built environment directly, drawing on existing building models~\citep{yin2023semantic,stuhrenberg2025liobim} or representing the scene as a graph of points and lines~\citep{zhao2026graphloc}. These approaches draw on different priors and knowledge for map compression, but they share a common challenge in determining which structures can be simplified while maintaining localisation accuracy, and how to detect when specific modelling choices degrade the pose estimate. Additional steps are also typically required to make the maps interpretable to operators, limiting their direct applicability in inspection and analysis.

Large language model (LLM) agents can draw on prior knowledge to propose which structures to retain in a compact map. They have also demonstrated the ability to create labelled, editable CAD elements in simulation \citep{hu2024scenecraft,lu2025ll3m} that are efficient to store and interpretable for operators. However, for localisation, visual similarity or overall reconstruction fidelity do not guarantee accurate pose estimates. Robot localisation accuracy depends on preserving surfaces that constrain lidar-based pose estimates and features that remain observable across different lidar sensors. Thus, using agents for map compression requires feedback that guides them towards preserving the geometric details useful for localisation.

We present an agentic real-to-sim mapping pipeline that uses localisation feedback to guide the construction of a compact CAD map from a single lidar mapping sequence. The pipeline uses a multi-agent structure in which agents take on complementary roles to build and refine the map using lidar measurements. The pipeline also identifies different factors of the localisation performance of the agent-drawn map via map quality evaluation tools, which yield targeted feedback for agents to refine the map geometry iteratively. We hypothesise that these task-driven feedbacks can help agents retain the geometry needed for localisation when compressing a lidar map into an editable CAD model. Additionally, the CAD elements are segmented and labelled by design, facilitating downstream inspection tasks. As far as the authors are aware, this is the first pipeline that successfully leverages agents to build maps for localisation from lidar mapping sequences. Our contributions are:

\begin{enumerate}
\item An agentic real-to-sim mapping pipeline in which agents take on complementary roles to construct a compact, editable CAD map from a single lidar mapping sequence;
\item A map quality evaluation that identifies where compression affects the estimated pose or prevents localisation, and guides revisions to the map geometry;
\item Evaluation of agent-built maps on tasks including pose tracking, global start-up, lidar generalisability, and downstream tasks.
\end{enumerate}

\section{Related Work}
\label{sec:related-work}

We review prior works in constructing compact maps for lidar localisation, and how agentic approaches to real-to-sim reconstruction and building modelling use sensor observations to construct 3D models.

\emph{Compact and structural 3D map construction.}
Prior work has explored which features a map needs to retain for accurate localisation. \citet{liu2023error} select lidar points according to their observability and the sensitivity of the pose estimate to each point. Other methods use the structure of the built environment directly. Graph-Loc~\citep{zhao2026graphloc} tracks against a compact graph of points and lines, while BIM-Loc~\citep{zhang2026bimloc} localises against an existing building information model and accounts for discrepancies between the model and the site. However, point selection and predefined structural priors offer limited guidance on how much geometric detail each building element needs for localisation. In contrast, our pipeline uses map quality evaluation to guide agents for targeted map improvements.

\emph{Agentic real-to-sim reconstruction.} Recent work uses agents to reconstruct scenes from real observations so that robot interactions can be reproduced in simulation~\citep{chen2026agentic,xu2026worldmirror}. WorldMirror checks whether a recorded robot trajectory can be replayed in the reconstructed scene, while SceneAgent uses visual inspection in the simulator to identify and repair reconstruction errors~\citep{hollis2026sceneagent}. LiteReality-Agent~\citep{huang2026literealityagent} constructs an interactive model of a room from RGB-D scans, using measurements from the scans to iteratively revise a Python program that specifies the scene. However, these works mostly focus on reconstruction of room-scale or tabletop scenes with visual observations. Our pipeline leverages lidar scans and localisation performance for guiding the agentic reconstruction.

\emph{Agentic building model construction.}
Recent works have also used LLM agents to construct and verify building models from point clouds. \citet{pan2026llmenabled} check connections between building elements, while S2Bench~\citep{du2026point} uses distances between measured points and modelled surfaces to guide geometric repairs. However, even close surface fits can mask a pose error during localisation, and our pipeline leverages map evaluation tests to guide agents to focus on features important for localisation.
\section{Method}
\label{sec:method}

\begin{figure*}[ht]
    \centering
    \includegraphics[width=\textwidth]{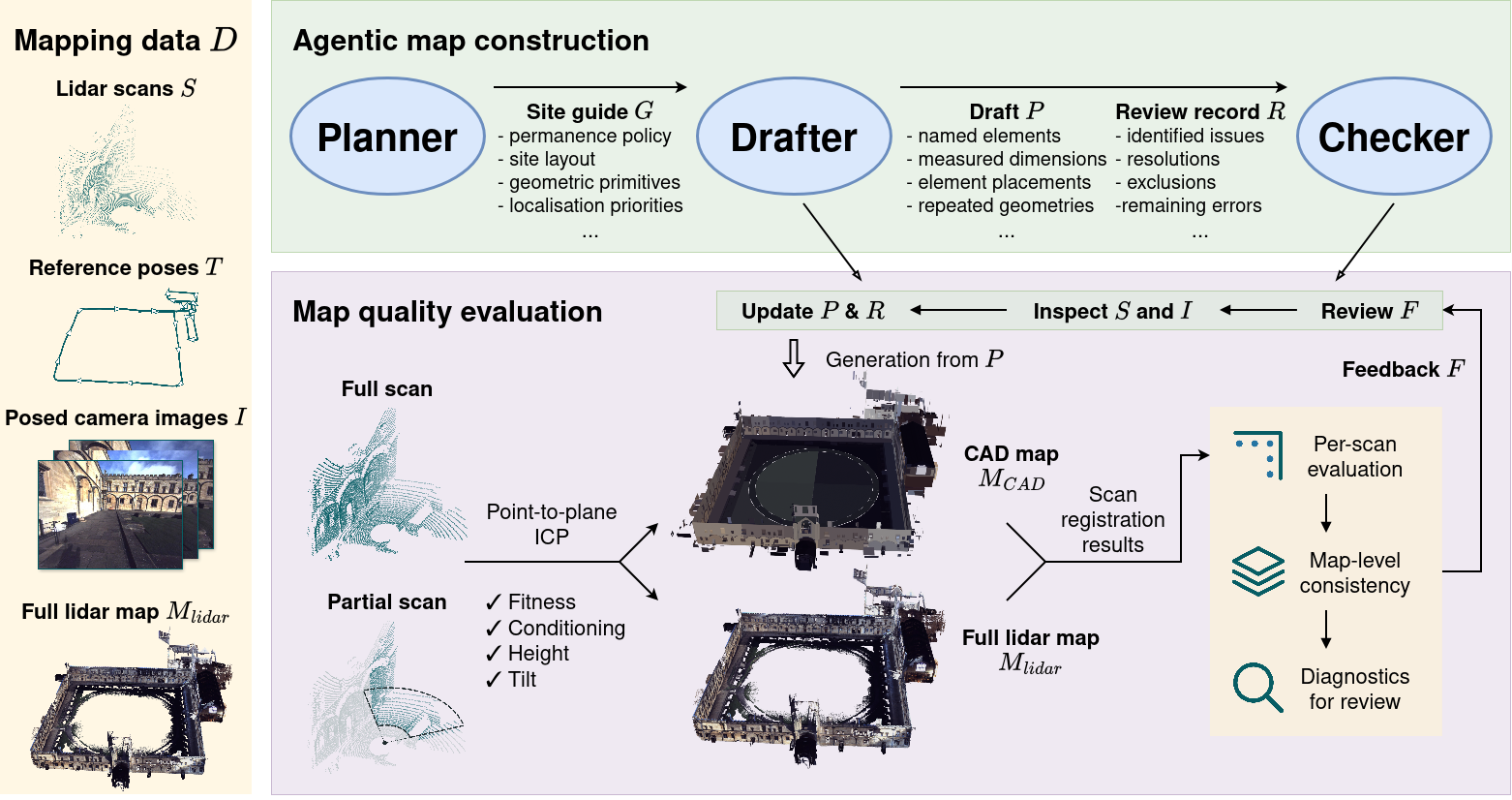}
    \caption{Method overview of the agentic real-to-sim mapping pipeline. Using data from a single mapping sequence $D$, the planner identifies structures relevant to localisation and prepares a site guide $G$. The drafter uses $G$ to construct a compact CAD map, which the checker independently evaluates. During drafting and checking, we register full and partial lidar scans against both the CAD and full lidar maps. The resulting map quality feedback $F$ guides the agents to inspect the corresponding scans and images, iteratively refine the CAD program $P$ and update the review record $R$.}
    \label{fig:method}
\end{figure*}

We construct a compact CAD map for lidar localisation using mapping data \(\mathcal{D}\) from a single mapping sequence. The sequence is assumed to provide lidar scans and their reference poses, \((\mathcal{S}_i,\mathbf{T}_i)_{i=1}^{N}\), together with posed camera images \(\mathcal{I}\) along the route. The index \(i\) runs over all \(N\) scans in acquisition order. Each scan \(\mathcal{S}_i\) is a point cloud in the lidar frame, and its reference pose \(\mathbf{T}_i \in \mathrm{SE}(3)\) transforms its points into the map frame. The scans are first merged into a full lidar map \(\mathcal{M}_{\mathrm{lidar}}\). The agents use the mapping data \(\mathcal{D}=\{\mathcal{S}_i,\mathbf{T}_i,\mathcal{I},\mathcal{M}_{\mathrm{lidar}}\}\) to construct the CAD map (\(\mathcal{M}_{\mathrm{CAD}}\)) as a set of named, editable elements. The pipeline also leverages a set of map evaluation tests based on \(\mathcal{D}\) to identify issues with \(\mathcal{M}_{\mathrm{CAD}}\) in feedback \(F\) and task the agents to resolve the issues. An overview of the methodology is shown in \cref{fig:method}.

\subsection{Agentic map construction}

In the proposed pipeline, a CAD map \(\mathcal{M}_{\mathrm{CAD}}\) is represented by a program \(P\). The pipeline organises map construction into successive planning, drafting and checking stages. At round \(r\), it executes the current program \(P_r\) to generate the CAD map and applies the map quality evaluation to obtain feedback \(F_r\). 

Specifically, the \emph{planner} is tasked to prepare a high-level site guide \(G\) describing the layout of the site. \(G\) identifies the different areas and the main building elements in the images, measures their dimensions in the lidar map and recommends a primitive formula for each family of repeated elements. It also proposes a permanence policy for deciding which structures to treat as fixed. To prioritise detail, it also ranks element families by how strongly their surfaces constrain poses along and across the route relative to their expected storage cost.

The \emph{drafter} uses the site guide \(G\) and mapping data \(\mathcal{D}\) to write the initial CAD program \(P_0\), which represents each building element as a named object. For repeated elements suggested by \(G\), it defines the geometry once as a primitive and places each instance at its measured position. The drafter also uses \(F_r\) to locate issues in \(\mathcal{M}_{\mathrm{CAD}}\) and consults the corresponding lidar scans and images in \(\mathcal{D}\) to revise \(P_r\) and produce \(P_{r+1}\). For each issue flagged in \(F_r\), the drafter also documents its resolution in a review record \(R\).

The \emph{checker} rebuilds the CAD map from the program \(P_f\) produced at the drafter's final round and independently applies the same map evaluation to obtain \(F\) for refinement, before consulting \(R\) to verify how the drafter addressed each issue.

Three principles guide the agentic map construction. Geometric prioritisation encourages the agents to retain structures that provide strong pose constraints relative to their storage cost. Evidence-based modelling requires the agents to justify geometric revisions using the mapping observations. Specifically, the localisation feedback $F_r$ identifies where to inspect the map, while the corresponding lidar scans and images in $\mathcal{D}$ inform whether and how the geometry should be revised. \emph{Independent verification} combines the checker's review with a separate evaluation of the map rebuilt by the operator script from the CAD program.

\subsection{Map quality evaluation}

In the proposed pipeline, the drafter and checker agents are guided by a map quality evaluation to preserve localisation-relevant details while writing the compressed map representation. The evaluation focuses on testing whether the compact CAD map captures geometric features in the full lidar map that constrain pose estimates from lidar observations. For map evaluation, we select keyframes at intervals from the full mapping sequence in \(\mathcal{D}\) and denote their indices by \(\mathcal{K}\subseteq\{1,\ldots,N\}\), where the keyframe index is \(k\in\mathcal{K}\).

\subsubsection{Per-scan evaluation}

For each keyframe, we register the scan \(\mathcal{S}_k\) to the CAD map \(\mathcal{M}_{\mathrm{CAD}}\) using point-to-plane iterative closest point (ICP), starting from the reference pose \(\mathbf{T}_k\). The registration yields an estimate of the robot's pose in the map frame, which is used to subsequently correct odometric drift. We apply four criteria to evaluate each scan registration. \emph{Fitness} measures the fraction of scan points in \(\mathcal{S}_k\) that are captured by surfaces in \(\mathcal{M}_{\mathrm{CAD}}\). \emph{Horizontal conditioning} measures whether the normals of the registered surfaces in \(\mathcal{M}_{\mathrm{CAD}}\) can constrain translation in both horizontal directions. We also bound the changes in height and tilt from the reference pose to reject implausible movement estimates.

\subsubsection{Map-level consistency}

To assess map-level consistency, we run the same scan registration using the full lidar map \(\mathcal{M}_{\mathrm{lidar}}\) and compare results with those from \(\mathcal{M}_{\mathrm{CAD}}\).

\emph{Full-scan consistency.} This checks whether all keyframe scans \(\mathcal{S}_k\) can be registered successfully to \(\mathcal{M}_{\mathrm{CAD}}\). Additionally, we also evaluate whether the pose corrections from \(\mathcal{M}_{\mathrm{CAD}}\) agree with those from registering with \(\mathcal{M}_{\mathrm{lidar}}\).

\emph{Partial scan.} We repeat the registration pipeline using angular sectors of each scan \(\mathcal{S}_k\) to identify regions in \(\mathcal{M}_{\mathrm{CAD}}\) that may be overlooked by checking registration with the full scan. We then evaluate the differences in pose estimates in \(\mathcal{M}_{\mathrm{CAD}}\) from \(\mathcal{M}_{\mathrm{lidar}}\) under the partial scans.

\emph{Acceptance and conditioning margins.} This check aims to prevent local agentic revisions from degrading localisation performance across \(\mathcal{M}_{\mathrm{CAD}}\). We evaluate each revision to limit any decrease in the number of registered partial scans and increase in weakly registered scans.

\subsubsection{Diagnostics for map revision}

We use additional diagnostics to identify where localisation may be unreliable and which elements of \(\mathcal{M}_{\mathrm{CAD}}\) the agent should inspect.

\emph{Error recovery.} At each selected keyframe \(k\), we perturb the reference pose \(\mathbf{T}_k\) to obtain several initial poses \(\widetilde{\mathbf{T}}_k^{(j)}\). For each perturbation, we register the scan to both \(\mathcal{M}_{\mathrm{CAD}}\) and \(\mathcal{M}_{\mathrm{lidar}}\) using \(\widetilde{\mathbf{T}}_k^{(j)}\) as initialisation, and compare the number of successful registrations. This is used to flag locations where the robot may have difficulty recovering from odometric drift.

\emph{Global start-up.} We render novel lidar scans at different locations in \(\mathcal{M}_{\mathrm{lidar}}\) and use Scan Context descriptors to retrieve similar scans from \(\mathcal{M}_{\mathrm{CAD}}\)~\cite{kim2018scan}. This evaluates whether the robot can recognise areas correctly. Separately, to test whether \(\mathcal{M}_{\mathrm{CAD}}\) can support pose verification during start-up, we select subsets of the input data \(\mathcal{D}\), merge the scans, and evaluate the resulting point cloud's fit to \(\mathcal{M}_{\mathrm{CAD}}\).

\emph{Geometric diagnosis.} We check for both surfaces in \(\mathcal{M}_{\mathrm{CAD}}\) that are unsupported by the input lidar scans, and for fixed surfaces in \(\mathcal{M}_{\mathrm{lidar}}\) that could constrain localisation but are missing from \(\mathcal{M}_{\mathrm{CAD}}\).

\emph{Element-wise attribution of pose discrepancies.} To identify which CAD elements contribute to pose discrepancies, we initialise \(\mathcal{S}_k\) at the pose estimated from \(\mathcal{M}_{\mathrm{lidar}}\) and register it to \(\mathcal{M}_{\mathrm{CAD}}\). At each ICP iteration, we group point-to-plane correspondences by CAD element and decompose the pose correction into contributions from individual elements. We define each element's contribution as its \emph{pull}, which depends on its geometric residuals and the pose constraints provided by all matched surfaces. We accumulate these pulls over successive iterations and flag for agent review the CAD elements that contribute most to the observed discrepancy between the pose estimates obtained from the two maps.

The map-level consistency criteria determine whether the map passes the quality evaluation. The diagnostics flag issues in the review record \(R\) for the agent to review without requiring full resolution.

\section{Experiments}
\label{sec:experiments}

The experiments examine whether the agent-built map \(\mathcal{M}_{\mathrm{CAD}}\) can preserve the performance of the lidar map \(\mathcal{M}_{\mathrm{lidar}}\) across localisation tasks on held-out mapping sequences.

\subsection{Datasets}

We evaluate localisation using the Oxford Spires dataset~\citep{tao2026oxford}, specifically Christ Church (Site 1) and Keble (Site 2). At each site, we use the data \(\mathcal{D}\) from one mapping sequence for map construction and evaluate localisation on separate held-out mapping sequences of the same site. Different sequences cover mostly the same areas of the site at different times, with different trajectories and observations. The dataset obtains the reference poses by registering the mobile lidar scans to an independent terrestrial laser survey~\citep{tao2026oxford}. Within a mapping sequence, keyframes are selected for each 1 m of translation or \(20^{\circ}\) of rotation. Each agent-built map \(\mathcal{M}_{\mathrm{CAD}}\) is stored as a Python program \(P\) that reconstructs the site in a Blender scene, and we measure map size from the compressed program. For scan registration, we sample the reconstructed surfaces in Blender at an average density of one point per 0.01 \(\mathrm{m}^2\) and retain the surface normal at each point.

\subsection{Agent configurations}

At each site, we separately run the pipeline with Claude Fable 5.2 and GPT-Astra 6.2 at xhigh effort, using the same mapping data \(\mathcal{D}\), role prompts and map quality evaluation tools. The planner prompt requests a measured site guide \(G\), the drafter prompt requests a Blender program guided by the site guide \(G\) and map evaluation feedback \(F\), and the checker prompt requests an independent review of the delivered map program \(P_f\) by the drafter.

We allow up to three rounds for planning and five each for drafting and checking. After each drafting or checking round, an operator script independently rebuilds the resultant program \(P\), runs the map quality evaluation and checks the review record \(R\). It returns the findings to the agent and initiates the next round if the map fails the map-level consistency criteria.

\subsection{Scan registration and map consistency criteria}

For keyframe scans \(\mathcal{S}_k\) in the mapping sequence, we accept a registration when at least half the scan points have a map correspondence within 0.15 m, horizontal conditioning is at least 0.25, and the height and tilt corrections are within 0.20 m and \(3^{\circ}\). To compute horizontal conditioning, we project the normals of the matched map surfaces onto the horizontal plane, sum their outer products and take the ratio of the smallest to the largest eigenvalue. For full scan consistency, we require a median horizontal pose difference of at most 1\,cm and a 90th-percentile difference of at most 2.5\,cm between registration to \(\mathcal{M}_{\mathrm{CAD}}\) and \(\mathcal{M}_{\mathrm{lidar}}\). For partial scans, this threshold is 10\,cm compared to the full-scan pose estimate on \(\mathcal{M}_{\mathrm{lidar}}\).

\subsection{Evaluation}

At each site, the agents construct the map using only the observations from a single mapping sequence. We evaluate the resulting map \(\mathcal{M}_{\mathrm{CAD}}\) on separate, held-out evaluation mapping sequences from the same site. We compare its localisation performance with that of the full lidar map \(\mathcal{M}_{\mathrm{lidar}}\) in pose tracking, localisation with a narrow lidar, and global start-up. The performance comparison is done with the lidar map for fairness because the CAD map is built from it.

\subsubsection{Pose tracking}

We evaluate how well the map corrects odometric drift through pose tracking. Specifically, for each held-out sequence of the site, FAST-LIO~\citep{xu2021fastlio} is used to estimate relative motion from the raw lidar and IMU measurements. Starting from the reference pose of the first scan, we accumulate these relative motions to obtain the odometry trajectory, with pose \(\hat{\mathbf{T}}^{\mathrm{odom}}_k\) at each keyframe \(k\). This pose is then used to initialise point-to-plane ICP registration for each scan \(\mathcal{S}_k\) in the held-out sequence against the map of the site. We apply the same fitness and horizontal conditioning thresholds for registration as the per-scan evaluation when building \(\mathcal{M}_{\mathrm{CAD}}\). An accepted registration adds an absolute pose constraint to the pose graph, which we optimise together with the relative odometry constraints. If a registration is rejected, the tracker continues on odometry until the subsequent accepted keyframe.

We also repeat the pose tracking experiment with controlled odometric drift to test how well each map corrects errors. Specifically, we perturb the reference pose with a heading bias of \(0.05^{\circ}\) per metre, a 1\% translation scale error and a random walk to obtain \(\widehat{\mathbf{T}}_k^{\mathrm{drift}}\)  and use that to initialise ICP. We compute horizontal absolute trajectory error (ATE) as the root-mean-square horizontal position error over all keyframes, then average the ATEs for each evaluation sequence with equal weight at each site. The pose tracking evaluation is performed on both \(\mathcal{M}_{\mathrm{CAD}}\) and on \(\mathcal{M}_{\mathrm{lidar}}\).

\subsubsection{Narrow lidars}

A robot may use a range sensor with a narrower field of view for localisation deployment than the lidar used for mapping. To evaluate robustness to this change, we test localisation with a narrow lidar. We divide every second keyframe scan \(\mathcal{S}_k\) of the evaluation sequence into four \(90^{\circ}\) azimuth sectors spanning \(\pm 35^{\circ}\) in elevation, and register each partial scan independently to each map. We then count successful registrations and evaluate whether these yield plausible pose estimates.

\subsubsection{Global start-up}

We also evaluate global start-up localisation without an initial pose estimate. For each site, we first render virtual lidar scans from \(\mathcal{M}_{\mathrm{CAD}}\) and \(\mathcal{M}_{\mathrm{lidar}}\) at the same locations on a 1 m grid over walkable ground, and compute a Scan Context descriptor for each rendered scan to build a retrieval database for each map~\cite{kim2018scan}. For every second keyframe scan in the evaluation sequence, we compute its Scan Context descriptor and retrieve the top five similar candidates from the database. To verify each candidate, we merge preceding scans of the query keyframe and register the resulting cloud to the map with ICP using the candidates' grid poses as the initial poses. We select the candidate with the highest ICP fitness and count the query as successful if the ICP-refined pose is within 2 cm horizontally and \(0.2^{\circ}\) in yaw of the reference pose.

\subsection{Semantic labelling}

We additionally evaluate whether the agent-built maps are able to correctly label the building elements in the program \(P\). For each site, we build a reference object list from camera images \(\mathcal{I}\) across the mapping sequences. We use SAM 3~\citep{carion2025sam} to segment objects and project their masks into lidar point clouds, and compare with each named building element in \(\mathcal{M}_{\mathrm{CAD}}\) for precision and recall. Precision is the fraction of building elements corresponding to a real object of the assigned class in the lidar map. Recall is the fraction of eligible reference objects represented by an element in \(\mathcal{M}_{\mathrm{CAD}}\).

\subsection{Baselines}

We compare the agent-built CAD map with six lidar map compression baselines using the same mapping sequence as inputs and identical localisation pipeline. G-PCC~\citep{graziosi2020overview} and RENO~\citep{you2025reno} encode voxel occupancy, while PIN-SLAM~\citep{pan2024pinslam} represents surfaces using features stored at neural points. We also include three geometric baselines as observation-ranked surfels~\citep{yin20213d}, budget-tuned plane polygons~\citep{oesau2023shape} and a screened Poisson mesh~\citep{kazhdan2013screened} simplified using quadric error metrics~\citep{garland1997surface}.
\section{Results}
\label{sec:results}

This section discusses the evaluation results of the agent-built maps. Across the two sites, the compressed CAD programs occupy 64.0 kB and 99.2 kB, whereas the lidar maps used for localisation occupy 52.7 MB and 62.5 MB, respectively. Thus, relative to the localisation maps, the CAD programs reduce storage by a factor of approximately 820 and 630.

\subsection{Pose tracking}

Across the two sites, corrections from the CAD maps reduce mean horizontal ATE from 2.93 cm with FAST-LIO odometry alone to 1.05 cm, close to that achieved using the full lidar maps at 0.81 cm, as seen in~\cref{tab:pose-tracking}. With injected odometric drift, mean ATE is 1.27 cm for the CAD maps and 0.98 cm for the full lidar maps, leaving a similar gap between the two. This is achieved with a much lower storage requirement, demonstrating that the pipeline is able to perform map compression without compromising on localisation performance.

\begin{table}[tbp]
\centering
\caption{Mean horizontal absolute trajectory error (ATE) and start-up success rates by site. Start-up tolerances are 2\,cm horizontally and \(0.2^\circ\) in yaw.}
\label{tab:pose-tracking}
\small
\setlength{\tabcolsep}{2pt}
\begin{tabular*}{\columnwidth}{@{\extracolsep{\fill}}lrrrr@{}}
\toprule
 & & \multicolumn{2}{c}{ATE (cm)} & \\
\cmidrule(lr){3-4}
Map & Size & FAST-LIO & \shortstack[r]{Drift} & \shortstack[r]{Start-up (\%)} \\
\midrule
\multicolumn{5}{@{}l}{\emph{Site 1}} \\
Odometry & ---     & 3.20 & ---  & ---  \\
\(\mathcal{M}_{\mathrm{lidar}}\)     & 52.7\,MB & 0.94 & 1.07 & 90.4 \\
\(\mathcal{M}_{\mathrm{CAD}}\) & 64.0\,kB & 1.04 & 1.30 & 89.6 \\
\addlinespace
\multicolumn{5}{@{}l}{\emph{Site 2}} \\
Odometry & ---     & 2.66 & ---  & ---  \\
\(\mathcal{M}_{\mathrm{lidar}}\)  & 62.5\,MB & 0.68 & 0.89 & 97.3 \\
\(\mathcal{M}_{\mathrm{CAD}}\) & 99.2\,kB & 1.05 & 1.23 & 93.3 \\
\bottomrule
\end{tabular*}
\end{table}

\begin{figure}[h!]
\centering
\includegraphics[width=0.85\columnwidth]{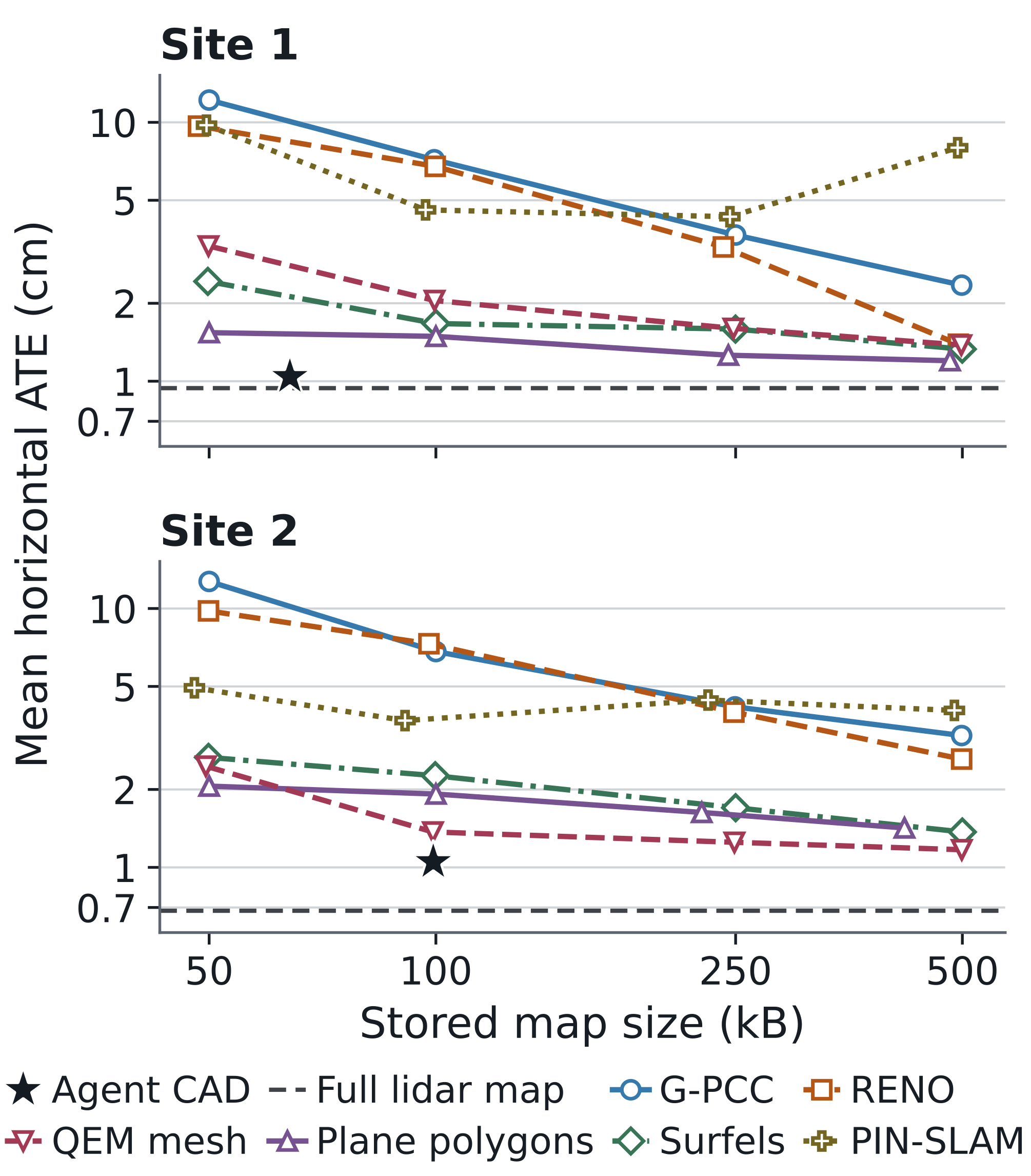}
\caption{Mean horizontal ATE versus stored map size. Stars mark the CAD maps and dashed lines the full lidar maps.}
\label{fig:pose-tracking}
\end{figure}

Additionally, pose tracking error is lower with the CAD maps than with any of the 100 kB baselines at either site, seen from~\cref{fig:pose-tracking}. The best 100 kB baseline at each site gives an ATE of 1.43 cm on average. Within the compression baselines, the RENO is closest, achieving an error similar to that of the CAD maps at an average map size of 872.6 kB, 10.7 times the CAD maps' average size of 81.6 kB. This illustrates the effectiveness of the pipeline for map compression.

\begin{figure}[h!]
\centering
\includegraphics[width=0.8\columnwidth]{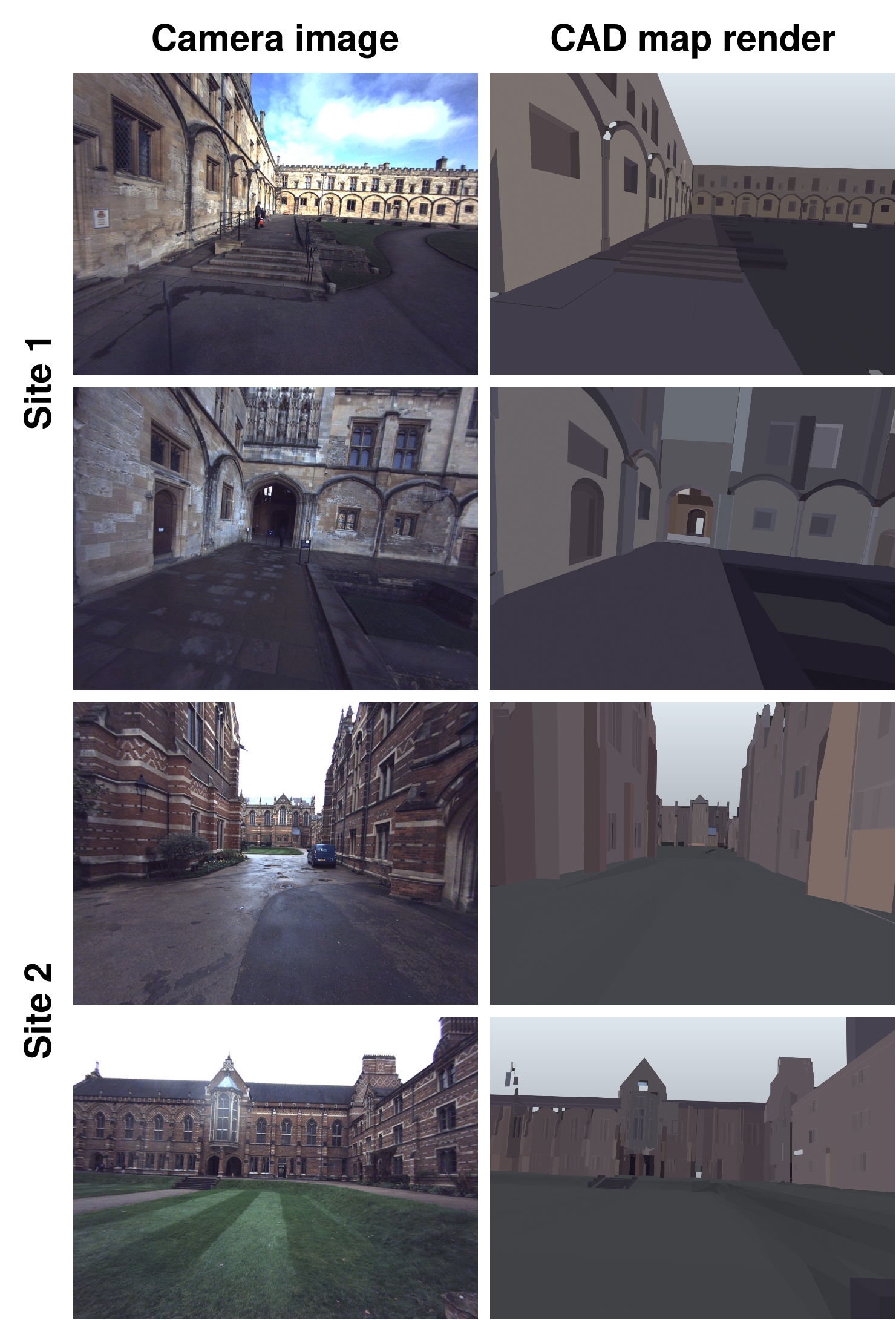}
\caption{Camera images (left) and corresponding views rendered from the agent-built CAD maps (right) at both sites. The maps retain geometric features such as steps and doorways while simplifying surface appearance.}
\label{fig:render}
\end{figure}

As seen in \cref{fig:render}, the agent-built CAD is able to capture geometric details such as stairs and doorways that help localisation, while removing textural details and mobile items such as vehicles and pedestrians in the scene. 

\subsection{Localisation with a narrow lidar}

With the lidar scan field of view restricted to \(90^{\circ}\), the CAD maps register 67.3\% of all partial scans and return a pose estimate within 10 cm of the reference for 66.4\%, at a similar level to the full lidar map. Most of the difference comes from the full lidar maps registering more partial scans. As seen in~\cref{tab:narrow-lidar-startup}, within the 100 kB baselines, RENO registers the largest share of partial scans (70.1\%), yet only 42.9\% of its partial scans are localised within 10 cm. These results demonstrate the robustness of the agent-built CAD against changes in the localisation lidar.

\begin{table}[h!]
\centering
\caption{Localisation rates (\%) averaged across sites. Off-route queries lie 2-15\,m from the nearest mapping keyframe.}
\label{tab:narrow-lidar-startup}
\small
\setlength{\tabcolsep}{2pt}
\begin{tabular*}{\columnwidth}{@{\extracolsep{\fill}}lrrrr@{}}
\toprule
 & \multicolumn{2}{c}{Partial scans} & \multicolumn{2}{c}{Start-up} \\
\cmidrule(lr){2-3}\cmidrule(l){4-5}
Map & Registered & Localised & In-map & Off-route \\
\midrule
\(\mathcal{M}_{\mathrm{lidar}}\)
  & 75.7 & 74.9 & 93.8 & 85.1 \\
\({\mathcal{M}_{\mathrm{CAD}}}\)
  & {67.3} & {66.4} & {91.5} & {90.8} \\
\midrule
\multicolumn{5}{@{}l}{\emph{100\,kB baselines}} \\
\begin{tabular}[c]{@{}l@{}}Surfels~\citep{yin20213d}\end{tabular}
  & 27.0 & 26.9 & 51.1 & 39.6 \\
QEM mesh~\citep{kazhdan2013screened,garland1997surface}
  & 62.8 & 59.3 & 81.1 & 74.6 \\
\begin{tabular}[c]{@{}l@{}}Plane polygons~\citep{oesau2023shape}\end{tabular}
  & 61.9 & 58.3 & 71.9 & 55.1 \\
G-PCC~\citep{graziosi2020overview}
  & 67.9 & 39.2 & 3.9 & 2.9 \\
RENO~\citep{you2025reno}
  & 70.1 & 42.9 & 3.7 & 3.7 \\
PIN-SLAM~\citep{pan2024pinslam}
  & 11.1 & 1.2 & 3.1 & 5.2 \\
\bottomrule
\end{tabular*}
\end{table}

\subsection{Global start-up}

\begin{figure}[h!]
\centering
\includegraphics[width=0.85\columnwidth]{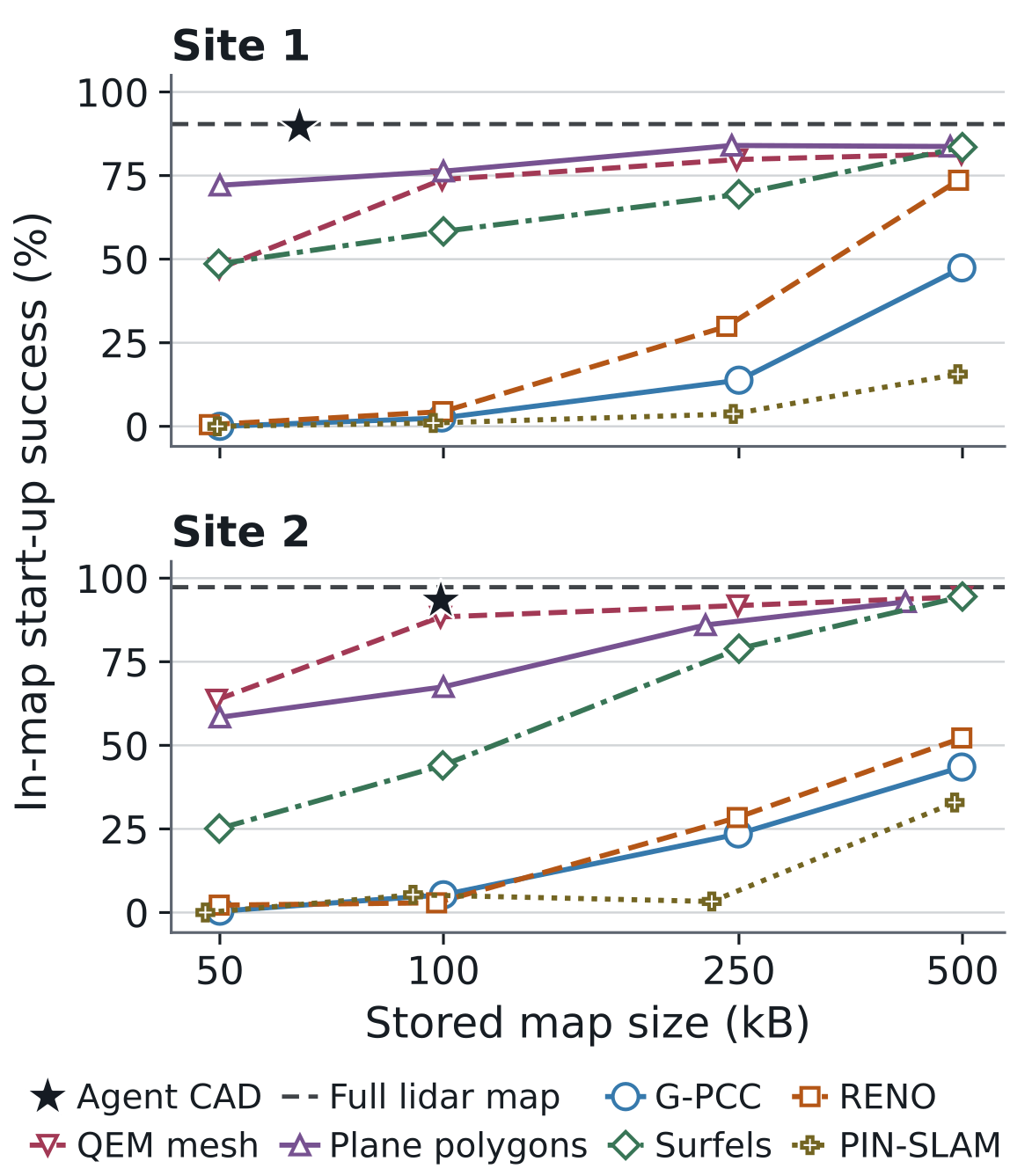}
\caption{In-map global start-up success versus stored map size. Stars mark the CAD maps and dashed lines the full lidar maps.}
\label{fig:start-up}
\end{figure}

As seen in~\cref{tab:narrow-lidar-startup}, without an initial pose estimate, the CAD maps localise 91.5\% of in-map queries within 2 cm horizontally and \(0.2^{\circ}\) in yaw, compared with 93.8\% for the full lidar maps and 81.1\% for the strongest 100 kB baseline. As seen in \cref{fig:start-up}, the baselines only approach the start-up localisation performance of the CAD maps at a size of around 500 kB. For queries 2-15\,m from the mapping route, the CAD maps achieve a 90.8\% success rate, compared with 85.1\% for the full lidar maps. It should be noted that the agents construct and refine the CAD maps using observations from a single mapping sequence. The results suggest that the geometric features captured by the agents also support localisation from viewpoints away from the mapping trajectory, demonstrating the utility of the agent-built map for global start-up localisation.

\subsection{Ablation}

\begin{table}[tbp]
\centering
\caption{Ablation results averaged across sites.}
\label{tab:ablation}
\small
\setlength{\tabcolsep}{2pt}
\begin{tabular*}{\columnwidth}{@{\extracolsep{\fill}}lrrrr@{}}
\toprule
 & \multicolumn{2}{c}{Fable} & Astra & Single agent \\
\cmidrule(lr){2-3}
Metric & Drafter & {Checker} & & \\
\midrule
Map size (kB) & 67.7 & {81.6} & 99.6 & 41.5 \\
\addlinespace
\multicolumn{5}{@{}l}{\emph{Mean horizontal ATE (cm)}} \\
FAST-LIO & 1.11 & {1.05} & 1.03 & 2.01 \\
Drift & 1.75 & {1.27} & 1.64 & 2.15 \\
\addlinespace
Start-up (\%) & 91.0 & {91.5} & 92.9 & 68.6 \\
\addlinespace
\multicolumn{5}{@{}l}{\emph{Partial-scan localisation (\%)}} \\
Registered & 61.3 & {67.3} & 64.1 & 60.1 \\
Localised & 60.7 & {66.4} & 62.9 & 56.4 \\
\bottomrule
\end{tabular*}
\end{table}

To evaluate the full pipeline, we compare with a single Fable agent prompted to reconstruct the site accurately. As seen in~\cref{tab:ablation}, the full pipeline with Fable reduces tracking error from 2.01 to 1.05 cm and increases start-up success from 68.6\% to 91.5\% compared to the single agent, demonstrating the utility of the pipeline for guiding the agents. We additionally ablate by removing the checker agent, which also leads to a decrease in the localisation performance, indicating the value of the multi-agent pipeline. Comparing the drafter and checker map results in \cref{tab:ablation}, mean ATE falls from 1.75 to 1.27\,cm under injected drift and from 1.11 to 1.05\,cm with FAST-LIO. The fraction of partial scans localised increases by 5.7 percentage points, while start-up success increases by 0.5 percentage points. These improvements come with an increase in mean map size from 67.7 to 81.6\,kB. Switching the agent between GPT Astra and Claude Fable did not lead to significant performance differences.

\subsection{Semantic labelling}
    
Across the two sites, the agent-built map achieves 98.5\% precision and 85.1\% recall in semantic labelling for windows, doors and steps, indicating an ability to supply accurate labels that are potentially useful for downstream tasks. These semantic labels make the compressed maps more interpretable to human operators and facilitate the identification and inspection of individual building elements.

\section{Conclusion}
We presented an agentic real-to-sim mapping pipeline that uses map evaluation tools to guide the construction of a compact, editable CAD map from a single lidar mapping sequence with multiple agents. Across different sites, the CAD maps reduced storage by a factor of 630-820 relative to the full lidar maps while maintaining localisation performance. The CAD maps also achieve robustness to narrow lidar sensors and high start-up localisation success rates, while providing useful semantic labels. The framework is shown to outperform prior baselines for map compression, illustrating a promising approach for map building for localisation.

% %% Use plainnat to work nicely with natbib. 
% \newpage
\bibliographystyle{plainnat}
\bibliography{references}

\end{document}